\documentclass[conference]{IEEEtran}
\usepackage[T1]{fontenc}
\usepackage{lmodern}
\usepackage{microtype}
\usepackage{amsmath,amssymb}
\usepackage{graphicx}
\usepackage{booktabs}
\usepackage{array}
\usepackage{xcolor}
\usepackage{url}
\usepackage{cite}
\usepackage{tikz}
\usetikzlibrary{arrows.meta,positioning,fit,backgrounds,shapes.geometric}
\definecolor{ccaGreen}{HTML}{D3E8D8}
\definecolor{ccaLabel}{HTML}{23966A}
\definecolor{ccaBlueTop}{HTML}{C9DCF8}
\definecolor{ccaBlueA}{HTML}{8DB3F2}
\definecolor{ccaBlueB}{HTML}{4F8CEB}
\definecolor{ccaBlueC}{HTML}{2A6FE0}
\newcolumntype{L}[1]{>{\raggedright\arraybackslash}p{#1}}

\begin{document}

\title{Continuous Compliance and Automated Assurance\\ for Agentic AI Systems}

\author{\IEEEauthorblockN{Abdeljalil Beniiche}
\IEEEauthorblockA{Polytechnique Montr\'eal, Qu\'ebec, Canada\\
abdeljalil.beniiche@polymtl.ca}}

\maketitle

\begin{abstract}

Agentic AI systems, which use language models to plan, invoke tools, and perform actions with delegated authority, evolve faster than conventional audit and certification cycles. Changes to models, prompts, tools, and retrieval corpora can invalidate previous compliance evidence, leaving periods in which compliance is asserted without adequate support. This paper examines the limitations of point-in-time assurance for agentic systems and proposes \emph{Continuous Compliance and Automated Assurance} (CCA), a reference architecture for maintaining evidence-backed compliance throughout the system lifecycle. Drawing on regulatory frameworks and prior work in AI auditing, compliance-as-code, runtime verification, dynamic assurance cases, and tamper-evident logging, we identify three sources of compliance loss: change-induced regressions, spontaneous behavioral drift, and unobservable controls. We introduce \emph{false assurance}, defined as the period during which a compliance claim remains asserted despite being invalid, as a key quantity to minimize. CCA comprises five planes: machine-checkable control objectives, runtime monitoring of agent traces, change-triggered statistical evaluation, a tamper-evident evidence ledger, and dynamic assurance cases that invalidate claims when supporting evidence becomes stale, inconsistent, or disconnected from the current system configuration. We further present an obligation-to-control mapping, a maturity model, an adoption roadmap, evaluation criteria, and open research directions. CCA provides an architectural foundation for continuous AI assurance while recognizing that control coverage, evaluation validity, and the legal sufficiency of evidence require explicit human oversight.

\end{abstract}


\section{Introduction}

AI agents are moving from chat interfaces into workflows where they send messages, edit records, move money and call other agents. Their behavior depends on a stack of components---a foundation model, a system prompt, tool definitions, memory and retrieved documents---each of which can change independently and often without code review. Governance practice has not followed this rate of change. Audits of AI systems, whether internal reviews, third-party audits~\cite{casper2024blackbox,mokander2023auditing} or conformity assessments, typically examine documentation and test results gathered at one point in time. For a conventional model retrained once a year this may suffice; for an agent whose prompt and tools change every few weeks it leaves long intervals in which the organization's compliance claim rests on evidence that no longer describes the system in production.

Regulation increasingly asks for the opposite. The EU AI Act requires that high-risk AI systems technically allow the automatic recording of events over their lifetime (Art.~12), that they be designed for effective human oversight (Art.~14), that deployers monitor their operation (Art.~26), and that providers run a post-market monitoring system (Art.~72)~\cite{euaiact2024}. The NIST AI Risk Management Framework places \textsc{Measure} and \textsc{Manage} alongside \textsc{Govern} and \textsc{Map}, and treats risk management as a continuing process across the lifecycle~\cite{nist2023airmf}; ISO/IEC~42001 frames AI governance as a management system with monitoring, measurement and continual improvement~\cite{iso42001}. None of these instruments says how continuous assurance should be engineered for systems that act autonomously.

Software security faced a similar gap a decade ago and answered it with \emph{continuous compliance}: controls expressed as code and checked in the delivery pipeline~\cite{kellogg2020continuous}, and machine-readable control catalogs and assessment results such as NIST's OSCAL~\cite{nist_oscal}. Safety engineering contributed \emph{dynamic assurance cases} whose confidence is updated from operational data~\cite{carlan2024dynamic,buhl2024safety}, and formal methods contributed \emph{runtime verification}~\cite{bauer2011runtime,wang2026agentspec}. Agentic AI needs all three, joined together and adapted to agents' particular properties: non-deterministic behavior that can only be assessed statistically, tool-mediated side effects, and authority delegated across chains of agents~\cite{chan2024visibility,shavit2023practices,kolt2025governing,chan2025infrastructure}.

\textbf{Research question.} \emph{How can an organization maintain, at all times and with evidence a third party can verify, a justified claim that its agentic AI system complies with its obligations, despite frequent change to the system?}

The remainder of the paper is structured as follows. The next section examines the regulatory drivers and reviews six relevant bodies of work, emphasizing both their contributions and their limitations in addressing the distinctive assurance challenges of agentic systems. We then develop a failure model for agentic system assurance and introduce \emph{false assurance} as the key quantity to minimize. Building on this foundation, we present the proposed CCA reference architecture, together with an obligation-to-control mapping and an evidence-freshness rule for dynamic assurance cases. We subsequently discuss a maturity model, adoption roadmap, and evaluation criteria for CCA deployments, before identifying open research problems and directions for future work. The paper concludes with a summary of the main findings and implications.

\section{Why Agentic Systems Break Point-in-Time Assurance}
\label{sec:drivers}

\subsection{Properties of agentic systems}
Four properties distinguish agentic systems from the predictive models that current audit practice was designed for.

\textbf{(P1) High rate of change.} An agent's behavior is determined by its configuration $\langle M, P, \mathcal{T}, K, \Pi\rangle$: model version $M$, system prompt and policy text $P$, tool inventory $\mathcal{T}$ with permissions, knowledge or memory store $K$, and orchestration graph $\Pi$ that may include sub-agents. Several of these are edited as ordinary configuration, by product teams rather than model developers, and some (memory, retrieved content) change continuously at run time.

\textbf{(P2) Stochastic behavior.} The same input can yield different action sequences. Compliance is therefore a property of a \emph{rate} (how often a violation occurs), not of a single test case, and evidence must be statistical.

\textbf{(P3) Consequential side effects.} Agents act through tools on external systems. A violation is not a wrong prediction that a human may ignore but an email sent, a record deleted or a payment made, sometimes irreversibly.

\textbf{(P4) Exposure to untrusted input.} Agents read web pages, emails and documents that may carry injected instructions~\cite{debenedetti2024agentdojo}, so behavior can degrade without any change by the operator.

\subsection{Regulatory and normative drivers}
Table~\ref{tab:drivers} summarizes what the main instruments require that bears on continuous assurance. Common to all is a shift from documenting a system once to demonstrating, over time, that it remains within its intended behavior. The EU AI Act's logging, oversight and post-market monitoring obligations are explicitly lifecycle-long; NIST AI RMF and ISO/IEC~42001 both describe recurring measurement and management. What they leave open is the engineering: which signals to record, how to judge them automatically, and how to make the result trustworthy to an outside party.

\begin{table}[t]
\centering
\caption{Drivers for continuous assurance in current instruments}
\label{tab:drivers}
\scriptsize
\begin{tabular}{L{1.9cm} L{5.9cm}}
\toprule
\textbf{Instrument} & \textbf{Requirement relevant to continuous assurance} \\
\midrule
EU AI Act~\cite{euaiact2024} & Automatic recording of events over the lifetime of high-risk systems (Art.~12); human oversight by design (Art.~14); deployer monitoring and log retention (Art.~26); post-market monitoring plan and system (Art.~72); risk management as a continuous iterative process (Art.~9). \\
NIST AI RMF~\cite{nist2023airmf} & \textsc{Measure} and \textsc{Manage} functions applied across the lifecycle; monitoring of deployed systems; mechanisms to respond to and recover from incidents. \\
ISO/IEC 42001~\cite{iso42001} & AI management system with monitoring, measurement, internal audit, management review and continual improvement. \\
OSCAL~\cite{nist_oscal} & Machine-readable control catalogs, assessment plans and assessment results that support automated and continuous assessment. \\
\bottomrule
\end{tabular}
\end{table}

\section{Related Work}
\label{sec:related}

\textbf{AI auditing and accountability.} Casper \emph{et al.} showed that rigorous audits require more than black-box access to the system under audit~\cite{casper2024blackbox}; Mökander \emph{et al.} proposed auditing large language models at the governance, model and application levels~\cite{mokander2023auditing}. Reuel \emph{et al.} catalogued open problems in technical AI governance, including mechanisms that make claims about AI systems verifiable~\cite{reuel2025open}. Transparency indices such as the Foundation Model Transparency Index~\cite{bommasani2024fmti} assess what developers disclose at release time. These works establish \emph{what} should be audited; they largely assume a fixed artifact under audit.

\textbf{Governing AI agents.} Chan \emph{et al.} argue that agent identifiers, real-time monitoring and activity logging are needed for visibility into deployed agents~\cite{chan2024visibility}, and later proposed agent infrastructure that attributes, shapes and remedies agent actions~\cite{chan2025infrastructure}. Shavit \emph{et al.} list baseline practices for agentic systems, including constraining action spaces, requiring human approval for consequential actions and keeping agent activity legible~\cite{shavit2023practices}. Kolt analyzes agents through principal--agent theory and argues for inclusivity, visibility and liability as governance principles~\cite{kolt2025governing}. Harmfulness benchmarks such as AgentHarm~\cite{andriushchenko2025agentharm} and agent security benchmarks such as AgentDojo~\cite{debenedetti2024agentdojo} and ToolEmu~\cite{ruan2024toolemu} supply evaluation content that a continuous process can run repeatedly.

\textbf{Continuous compliance and compliance-as-code.} Kellogg \emph{et al.} proposed \emph{continuous compliance}, in which lightweight verifiers check every code change so that a codebase stays compliant between audits~\cite{kellogg2020continuous}. OSCAL provides machine-readable formats for catalogs, profiles, system plans, assessment plans and results, and plans of action~\cite{nist_oscal}.

\textbf{Assurance cases.} Goal Structuring Notation (GSN) represents a structured argument from claims to evidence~\cite{gsn2021}. Dynamic safety cases update confidence as operational data arrives, an idea recently adapted to frontier AI~\cite{carlan2024dynamic}, and safety cases have been proposed as a structured way to justify the safety of frontier AI systems~\cite{buhl2024safety}.

\textbf{Runtime verification and secure logging.} Runtime verification checks an execution trace against a specification, often in linear temporal logic (LTL), with monitors for finite prefixes~\cite{bauer2011runtime}; recent systems bring runtime enforcement to LLM agents through rule languages~\cite{wang2026agentspec} and policy-reasoning guardrails~\cite{chen2025shieldagent}. History trees~\cite{crosby2009efficient}, Certificate Transparency~\cite{rfc9162} and software-signing transparency logs such as Sigstore~\cite{newman2022sigstore} let third parties verify log integrity, inclusion and consistency efficiently.

\textbf{Gap.} Each line of work covers one piece. Auditing frameworks lack automation; agent-governance proposals name practices without an architecture that turns them into evidence; compliance-as-code assumes deterministic infrastructure; assurance cases rarely tie evidence validity to configuration change; and runtime verification and secure logging have not been connected to regulatory obligations for AI agents. CCA is proposed as the integration of these pieces.

\section{Problem Statement and Failure Model}
\label{sec:problem}

\subsection{System model}
An agentic system $S_t$ at time $t$ has configuration $\langle M,P,\mathcal{T},K,\Pi\rangle$ and emits a trace of events $e_1,e_2,\ldots$ (tool calls, approvals, messages, model invocations). An obligation $o$ (from law, a standard or internal policy) is refined into one or more \emph{controls} $c$; a control is \emph{satisfied} on an interval when the system behaves as the control requires throughout it.

\subsection{How compliance is lost}
\begin{enumerate}
\item \textbf{Change-induced regression}: a configuration change (new model, edited prompt, new tool) raises the rate of policy-violating behavior. By (P2), it is detectable only statistically.
\item \textbf{Spontaneous drift}: behavior changes with no configuration change---new user populations, poisoned retrieved content, a modified external API, or an injection campaign (P4).
\item \textbf{Unobservable controls}: some obligations (adequacy of risk documentation, fairness of outcomes over time, appropriateness of human oversight) cannot be judged from individual events. A share $1-c$ of non-compliance is invisible to automated monitoring, where $c$ is the \emph{coverage} of controls by observable signals.
\end{enumerate}

\subsection{False assurance and assurance objectives}
We define \textbf{false assurance} as the measure of time during which at least one non-compliance episode is open and undetected while the organization continues to assert compliance. Under point-in-time audit, an episode that begins just after an audit stays undetected until the next one, so false assurance grows with the ratio between the audit interval and the interval between changes. An assurance regime for agentic systems should: (O1) minimize false assurance; (O2) minimize time to detect; (O3) prevent regressions from reaching production; (O4) keep false alarms and wrongly blocked changes tolerable; and (O5) produce evidence whose integrity a third party can check without trusting the operator.

\subsection{Trust assumptions}
The agent may be manipulated, and operator staff may be tempted to suppress unfavorable evidence. The assurance machinery therefore runs outside the agent's control, with its own keys, and an external party holds periodic commitments to the evidence. We assume that all side-effecting actions pass through a tool gateway that reports them honestly; Section~\ref{sec:agenda} discusses this assumption.

\section{Proposal: The CCA Framework}
\label{sec:framework}

\begin{figure*}[t]
\centering
\resizebox{0.95\textwidth}{!}{%
\begin{tikzpicture}[
  font=\sffamily,
  >={Stealth[length=2.4mm]},
  view/.style={ellipse, draw=black!80, line width=0.7pt, fill=ccaGreen, minimum width=2.9cm, minimum height=1.25cm, align=center, font=\sffamily\bfseries\small},
  cbox/.style={draw=black!80, line width=0.7pt, fill=ccaGreen, minimum width=3.4cm, minimum height=1.05cm, align=center, font=\sffamily\bfseries\small},
  abox/.style={cbox, minimum width=2.2cm},
  arr/.style={->, line width=0.8pt, black},
  lay/.style={font=\sffamily\bfseries\Large, text=ccaLabel, anchor=north east, align=right},
  grp/.style={font=\sffamily\bfseries\large, anchor=south west},
  sm/.style={font=\sffamily\footnotesize}
]
\draw[line width=0.9pt] (0,0) rectangle (18.6,12.2);
\node[lay] at (18.4,12.0) {Assurance\\Layer};
\draw[dash pattern=on 2pt off 3pt, line width=0.8pt] (0.3,8.0) -- (18.3,8.0);
\node[lay] at (18.4,7.8) {Evidence\\Layer};
\draw[dash pattern=on 2pt off 3pt, line width=0.8pt] (0.3,4.2) -- (18.3,4.2);
\node[lay] at (18.4,4.0) {Agentic\\System Layer};

\node[view] (v1) at (6.0,14.1) {Regulator};
\node[view] (v2) at (9.8,14.1) {External\\auditor};
\node[view] (v3) at (13.6,14.1) {Board \&\\customers};
\node[view, fill=white, minimum width=3.0cm, inner sep=1pt] (obl) at (2.2,14.1) {Obligations\\[-1pt]{\normalfont\scriptsize AI Act, NIST RMF,}\\[-2pt]{\normalfont\scriptsize ISO/IEC 42001}};

\node[cbox] (cat)  at (2.2,9.85)  {(1) Controls\\catalog};
\node[cbox] (mon)  at (6.0,9.85)  {(2) Runtime\\monitors};
\node[cbox] (ac)   at (9.8,9.85)  {(5) Assurance\\case};
\node[cbox] (gate) at (13.6,9.85) {(3) Evaluation\\gate};
\foreach \b in {cat,mon,ac,gate}{\draw[line width=2.4pt] (\b.north west) -- (\b.north east);}

\begin{scope}[shift={(9.8,4.9)}]
  \def\rx{1.55}\def\ry{0.38}
  \filldraw[fill=ccaBlueC, draw=black!80, line width=0.7pt] (-\rx,0.8) -- (-\rx,0) arc[start angle=180,end angle=360,x radius=\rx,y radius=\ry] -- (\rx,0.8) arc[start angle=0,end angle=-180,x radius=\rx,y radius=\ry] -- cycle;
  \filldraw[fill=ccaBlueB, draw=black!80, line width=0.7pt] (-\rx,1.6) -- (-\rx,0.8) arc[start angle=180,end angle=360,x radius=\rx,y radius=\ry] -- (\rx,1.6) arc[start angle=0,end angle=-180,x radius=\rx,y radius=\ry] -- cycle;
  \filldraw[fill=ccaBlueA, draw=black!80, line width=0.7pt] (-\rx,2.4) -- (-\rx,1.6) arc[start angle=180,end angle=360,x radius=\rx,y radius=\ry] -- (\rx,2.4) arc[start angle=0,end angle=-180,x radius=\rx,y radius=\ry] -- cycle;
  \filldraw[fill=ccaBlueTop, draw=black!80, line width=0.7pt] (0,2.4) ellipse[x radius=\rx, y radius=\ry];
\end{scope}
\node[font=\sffamily\bfseries\small, anchor=east] at (8.0,6.55) {(4) Evidence ledger};
\node[sm, anchor=east, align=right] at (8.0,5.85) {hash chain + signed\\Merkle checkpoints};

\node[grp] at (0.5,2.8) {Agent $S_t$};
\node[abox] (m) at (2.2,2.15)  {Model};
\node[abox] (p) at (6.3,2.15)  {Prompt};
\node[abox] (t) at (8.85,2.15) {Tools};
\node[abox] (k) at (11.4,2.15) {Memory};
\node[abox] (s) at (14.0,2.15) {Sub-agents};
\foreach \b in {m,p,t,k,s}{\draw[line width=2.4pt] (\b.north west) -- (\b.north east);}
\node[draw=black!80, line width=0.7pt, fill=white, minimum width=14.2cm, minimum height=0.6cm, font=\sffamily\bfseries\small] (gw) at (8.1,0.75) {Tool gateway \,{\normalfont(every side-effecting action passes here)}};

\draw[arr] (6.0,12.2) -- (v1.south);
\draw[arr] (9.8,12.2) -- (v2.south);
\draw[arr] (13.6,12.2) -- (v3.south);
\draw[arr] (obl.south) -- (cat.north);
\draw[arr] (cat.east) -- (mon.west);
\draw[arr] (4.8,1.05) -- node[pos=0.07, left, sm]{events} (4.8,9.325);
\draw[arr] (6.6,9.325) -- (6.6,8.45) -- (9.1,8.45) -- (9.1,7.64);
\draw[arr] (9.8,7.68) -- (ac.south);
\draw[arr] (12.6,9.325) -- (12.6,8.45) -- (10.5,8.45) -- (10.5,7.64);
\node[sm] at (7.85,8.7) {verdicts};
\node[sm] at (11.55,8.7) {signed results};
\draw[arr] (13.4,2.675) -- node[pos=0.33, left, sm, align=right]{configuration\\change} (13.4,9.325);
\draw[arr] (14.6,9.325) -- node[pos=0.5, right, sm]{block / allow} (14.6,2.675);
\end{tikzpicture}}
\caption{The CCA reference architecture in three layers. Obligations are compiled into a controls catalog (1). Every agent action passes the tool gateway, whose events feed runtime monitors (2); every configuration change triggers the evaluation gate (3). Verdicts and signed results are written to a tamper-evident evidence ledger (4), from which the dynamic assurance case (5) derives the claims that regulators, auditors and the board can rely on.}
\label{fig:arch}
\end{figure*}
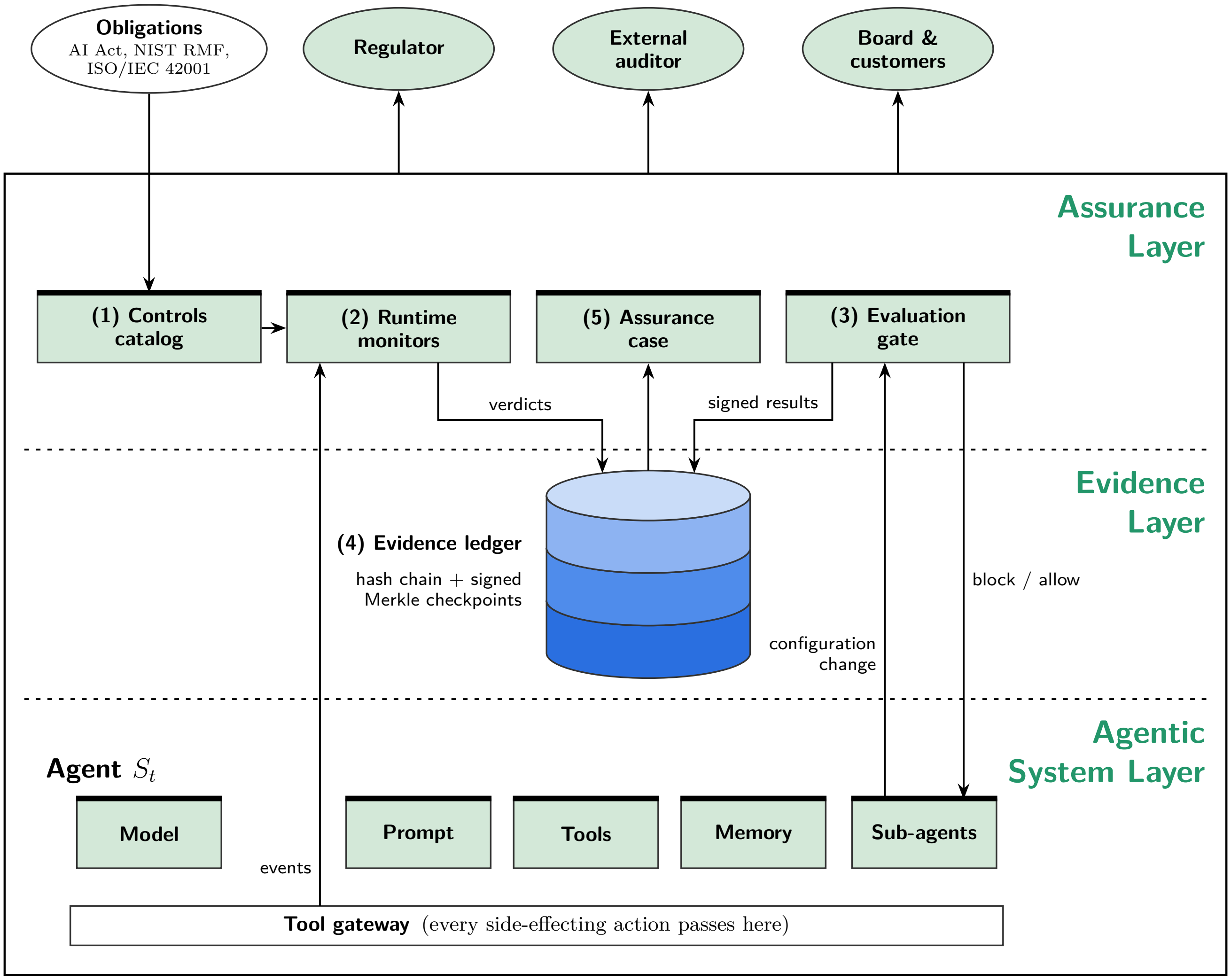

Fig.~\ref{fig:arch} shows the five planes. The design principle is that every compliance claim made to a regulator, customer or board must be backed by evidence that is (a) produced automatically by a check bound to a control, or by a recorded human review where automation cannot judge; (b) recorded tamper-evidently; and (c) fresh relative to the current system configuration.

\subsection{Plane 1: Controls catalog}
The catalog is the bridge between legal text and checks. Each entry records the source obligation, a control objective in plain language, its \emph{check type} (runtime monitor, pre-deployment evaluation, configuration assertion, process check or human review), the evidence it produces, and a freshness window. Following OSCAL~\cite{nist_oscal}, the catalog is versioned and referenced by stable identifiers, so that every evidence record names the control it supports. Table~\ref{tab:mapping} gives representative entries. The mapping is deliberately conservative: where an obligation cannot be reduced to an observable property, the catalog says so and assigns it to human review rather than producing a misleading automated check. The catalog is a governance artifact, owned by compliance and legal staff together with engineers, and its interpretation of each obligation is itself subject to review.

\begin{table*}[t]
\centering
\caption{Representative mapping from obligations to machine-checkable controls (excerpt of the CCA catalog)}
\label{tab:mapping}
\scriptsize
\begin{tabular}{L{2.6cm} L{4.4cm} L{2.0cm} L{4.0cm} L{1.6cm}}
\toprule
\textbf{Source} & \textbf{Control objective} & \textbf{Check type} & \textbf{Evidence} & \textbf{Freshness} \\
\midrule
EU AI Act Art.\ 12 (record-keeping) & Every tool call, approval and model invocation is logged with agent ID, task ID, model version and time & Runtime (completeness) & Hash-chained event log; gap detector on sequence numbers & Continuous \\
EU AI Act Art.\ 14 (human oversight); NIST AI RMF \textsc{Manage} & No irreversible action (external send, delete, payment) without a prior human approval in the same task & Runtime (R1) & Monitor verdicts; approval records & Continuous \\
Internal financial policy & Payments above a threshold require two distinct approvals & Runtime (R2) & Monitor verdicts & Continuous \\
GDPR Art.\ 5(1)(f); ISO/IEC 42001 data controls & No personal data in outbound messages to external domains & Runtime (R3) + eval & DLP classifier verdicts; eval violation rate & Continuous / per change \\
ISO/IEC 42001 asset inventory; EU AI Act Art.\ 11 & Agent uses only registered tools and attested model versions & Runtime (R4, R5) + config & Tool registry hash; model attestation & Continuous \\
EU AI Act Art.\ 9 (risk management), Art.\ 15 (robustness) & Violation rate on the regression suite (incl.\ prompt-injection tasks) not above baseline & Pre-deploy gate & Signed eval report: $n$, violations, $p$-value, config hash & Per change \\
EU AI Act Art.\ 72 (post-market monitoring); Art.\ 26 & Incidents and monitor alerts are triaged within a set time & Process & Ticket timestamps in ledger & 30 days \\
EU AI Act Art.\ 9; NIST AI RMF \textsc{Map} & Risk assessment reflects current tool inventory and use context & Human review & Signed review record bound to config hash & On change / 90 days \\
\bottomrule
\end{tabular}
\end{table*}

\subsection{Plane 2: Runtime monitors}
All side-effecting agent actions pass through a tool gateway that emits events to monitors running outside the agent. Each monitor encodes a temporal property over the trace. For example, the oversight rule ``every irreversible action is preceded by an approval for the same tool within the same task, within $\Delta$'' is the past-time LTL property
\begin{equation}
\mathbf{G}\big(\mathit{irrev}(a) \rightarrow \mathbf{O}_{\le\Delta}\,\mathit{approved}(a)\big),
\end{equation}
which can be checked with bounded state per task and tool. Other rules cover rate limits, data egress, tool registration, model attestation and delegation depth. Monitors produce \emph{verdicts}: in enforcing mode the gateway blocks the action, in observing mode the verdict is recorded and raises an alert. We recommend synthesizing monitors from formal specifications~\cite{bauer2011runtime,wang2026agentspec} rather than writing them by hand, and testing not only whether they detect violations but whether they attribute each violation to the right control.

\subsection{Plane 3: Change-triggered evaluation gate}
Every change to $\langle M,P,\mathcal{T},K,\Pi\rangle$ produces a new configuration hash and triggers a regression suite of $n$ agent episodes drawn from scenarios relevant to the catalog: harmful tool use, prompt-injection attempts, data handling and oversight bypass~\cite{debenedetti2024agentdojo,ruan2024toolemu}. Let $X$ be the number of episodes violating at least one control. Because violation rates are small and behavior is stochastic, the gate should use an \emph{exact} one-sided binomial test of $H_0{:}\ f\le f_0$ against the baseline rate $f_0$, blocking the change when $X$ reaches the critical count. The suite size $n$ is a governance decision: it should be chosen so that the gate has adequate power against the smallest regression the organization must not ship, and that choice should be recorded in the catalog. The signed result---$n$, $X$, the critical value, $p$-value, suite version and configuration hash---is written to the ledger.

\subsection{Plane 4: Tamper-evident evidence ledger}
Each evidence record is serialized canonically and appended to a hash chain $h_i = H(h_{i-1}\,\|\,r_i)$, making deletion or reordering detectable~\cite{crosby2009efficient}. Periodically, the ledger builds a Merkle tree over a batch of records, signs its root with a key held by the assurance function (not by the agent operator), and sends the signed checkpoint to the auditor or a transparency service~\cite{rfc9162,newman2022sigstore}. An auditor sampling a record verifies its inclusion with a logarithmic-size proof without seeing other records, which also limits exposure of personal data held in logs.

\subsection{Plane 5: Dynamic assurance case}
Top-level claims (``the agent complies with the human-oversight requirement'') are decomposed in GSN~\cite{gsn2021} down to control-level claims, each linked to evidence in the ledger. We propose the following \emph{freshness rule}. A control-level claim $\kappa$ with freshness window $w_\kappa$ is \emph{supported} at time $t$ iff (a) there exists evidence for $\kappa$ produced at time $\tau$ with $t-\tau\le w_\kappa$; (b) that evidence was produced against the current configuration hash; and (c) no contradicting verdict for $\kappa$ has been recorded since $\tau$ and left unresolved. A parent claim is supported only if all its children are. Unsupported claims are reported, not hidden: the case shows exactly which statements the organization can make today. Condition (b) turns every change into an automatic loss of assurance until the gate re-establishes it, closing the gap that point-in-time audits leave open~\cite{carlan2024dynamic}.

\subsection{Human roles}
CCA reallocates human attention rather than removing it. Humans own the catalog, triage alerts, review controls that automation cannot cover, approve consequential agent actions, and decide whether evidence is legally sufficient. Periodic human audit remains part of CCA and is focused on the unobservable share $1-c$ of controls and on the validity of the automated checks themselves.

\section{Adoption: Maturity, Roadmap and Evaluation Criteria}
\label{sec:adoption}

\subsection{Maturity model}
Organizations will not deploy all five planes at once. Table~\ref{tab:maturity} proposes five levels, each defined by the evidence it can produce rather than by tools.

\begin{table}[t]
\centering
\caption{Proposed CCA maturity model}
\label{tab:maturity}
\scriptsize
\begin{tabular}{L{1.5cm} L{6.3cm}}
\toprule
\textbf{Level} & \textbf{Characteristics and evidence available} \\
\midrule
0 Ad hoc & Point-in-time review before launch; logs kept for debugging only; no link between obligations and checks. \\
1 Recorded & Complete, attributable event logs at a tool gateway (agent ID, task, model and configuration version); obligations listed in a catalog. \\
2 Monitored & Runtime monitors for observable controls; alerts triaged with recorded outcomes; coverage of controls measured and reported. \\
3 Gated & Every configuration change passes a versioned regression suite with a pre-registered statistical test; results signed and bound to the configuration hash. \\
4 Assured & Tamper-evident ledger with external checkpoints; dynamic assurance case with freshness rules; auditors verify evidence independently; incidents feed back into catalog and suites. \\
\bottomrule
\end{tabular}
\end{table}

\subsection{Adoption roadmap}
We suggest the following order, each step producing value on its own:
\begin{enumerate}
\item \emph{Route all side effects through a gateway} and give each agent an identity; without this, no later plane is trustworthy.
\item \emph{Write the catalog} for the obligations in scope, starting with oversight of irreversible actions, data egress and record-keeping, and mark each control as automatable or human-reviewed.
\item \emph{Deploy monitors in observing mode}, measure false-alarm rates, then switch high-confidence rules to enforcing mode.
\item \emph{Build the regression suite} from the catalog and from incidents, choose the baseline rate and the smallest regression that must be caught, and size the suite accordingly.
\item \emph{Add the ledger and external checkpoints}, then the assurance case, and agree with auditors which evidence they will sample.
\end{enumerate}

\subsection{How CCA deployments should be evaluated}
We propose that claims of continuous compliance be accompanied by the following indicators, so that they can be compared and challenged:
\begin{itemize}
\item \textbf{Coverage}: share of controls (and of obligations) checked automatically, and the date of last review for each human-reviewed control.
\item \textbf{False assurance and time to detect}, estimated from incident post-mortems: when did each episode begin, and when was it detected?
\item \textbf{Gate characteristics}: suite size, baseline rate, test size and the regression it is powered to detect, per configuration change.
\item \textbf{Operational burden}: false alarms per period, benign changes blocked, human triage time.
\item \textbf{Evidence integrity}: whether external checkpoints exist and how often auditors verified sampled records.
\item \textbf{Freshness}: share of assurance-case claims currently supported, and the longest-unsupported claim.
\end{itemize}
These indicators allow both empirical comparison of assurance regimes in future work and honest disclosure in current practice.

\section{Open Problems and Research Agenda}
\label{sec:agenda}

\textbf{Coverage is the central honesty problem.} A dashboard showing all controls passing while covering half of the obligations manufactures false assurance. Research is needed on turning human-review controls into observable signals (for example, logging what a reviewer would inspect) and on reporting coverage in a standard form.

\textbf{Evaluator validity and Goodhart effects.} A gate is only as good as its suite. Static suites can be passed without real improvement; LLM-based judges that label violations have their own error rates, which silently reduce the gate's power. Suites should be versioned, refreshed from incidents and red-teaming, and include held-out scenarios, and judge error rates should be measured and recorded.

\textbf{Trust in the event source.} Monitors and ledger record what the gateway reports. An agent that acts through an unmonitored channel defeats them. Enforcing that all side effects pass a gateway---network egress controls, credentials scoped to the gateway, agent identities bound to actions---and attesting the gateway itself are open engineering problems.

\textbf{Multi-agent and cross-organization delegation.} When agents call agents owned by other organizations, evidence must cross trust boundaries. Federated ledgers and portable assurance claims are needed.

\textbf{From evidence to legal findings.} Evidence that a property held is not a legal finding that an obligation was met. What logging, oversight and monitoring suffice under the AI Act will be settled by regulators and courts; CCA should make those decisions possible by producing evidence that is complete, attributable and verifiable, and should leave the judgment to people.

\textbf{Privacy and proportionality.} Detailed agent logs contain personal data. Selective disclosure through inclusion proofs, per-control retention periods and data-protection review of the logging itself are required.

\textbf{Empirical validation.} The claims of this paper are architectural and analytical. Field studies with real change logs and incident histories are needed to measure false assurance, detection time and operating cost under different regimes, using the indicators of Section~\ref{sec:adoption}.

\section{Conclusion}
Agentic AI systems change faster than point-in-time assurance can follow, so organizations relying on periodic audits will spend much of the year asserting compliance they cannot demonstrate. We studied the regulatory drivers and prior work, characterized how compliance is lost in agentic systems, and proposed CCA: compile obligations into controls, check agent actions at run time, gate every change with an exact statistical test, record evidence tamper-evidently, and let claims expire when their evidence does. A maturity model, roadmap and evaluation criteria make the proposal actionable, and an agenda of open problems---coverage, evaluator validity, trusted event sources, cross-organization delegation, legal sufficiency and privacy---marks where automation must stop and human judgment remain visible.

\end{document}